\documentclass{llncs}
\usepackage{graphicx} 
\usepackage{booktabs} 
\usepackage{makecell}
\usepackage{siunitx}
\usepackage{amsmath}
\usepackage{amsfonts}
\makeatletter
\renewcommand\@fnsymbol[1]{\ensuremath{%
   \ifcase#1\or *\or \dagger\or \ddagger\or
   \mathsection\or \mathparagraph\or \|\or **\or
   \dagger\dagger \or \ddagger\ddagger \else\@ctrerr\fi}}
\makeatother

\title{Two-Stage Classification of Bank Transaction with Decision Trees and MLP-Mixer\thanks{Author's version. Accepted at the 30th International Conference on Technologies and Applications of Artificial Intelligence (TAAI 2025), Taipei, Taiwan, December 13--14, 2025. To appear in Springer CCIS.}}
\author{Risako Oh\inst{1}\thanks{Corresponding author. Email: risako-aoki@freee.co.jp} \and Hanhua Zhu\inst{1, 2} \and Hiroyuki Tanaka\inst{1}\and Jack Nikodem
}
\institute{freee K.K., Tokyo, Japan\\
\and
GSII, The University of Tokyo, Tokyo, Japan
}
\date{September 2025}

\begin{document}

\maketitle

\begin{abstract}
Automatic classification of bank transactions is essential for understanding customer behavior and enabling fraud prevention, risk reduction, and tailored financial services. However, this task faces significant challenges including numerous categories and varying vocabularies across companies. A single shared model cannot handle company-specific distribution shifts, while separate models per company lead to poor performance for companies with limited data and high maintenance costs. We propose a practical two-stage model that combines lightweight, company-specific decision-tree rules with a single, shared MLP-Mixer model. For each company, we train a decision tree and convert root-to-leaf paths into candidate rules, retaining only those above an accuracy threshold. At inference, transactions matching a rule are labeled immediately; others fall back to the shared MLP-Mixer. Evaluated on a large private multi-company dataset and the public MoneyData corpus, our approach delivers strong accuracy with improved interpretability and lower inference cost. On the private dataset, the two-stage model outperforms both single-model baselines across all company groups. On MoneyData, while the shared MLP-Mixer achieves highest accuracy, the two-stage model reaches comparable performance while being significantly faster. These results show that combining company-level rules with a shared model offers a favorable balance among accuracy, speed, interpretability, and operational cost.
\end{abstract}


\section{Introduction}
With the growing adoption of open banking APIs and broader financial data connectivity, automatic classification of bank transactions has become a core enabler for understanding customer behavior and, based on that understanding, preventing fraud, reducing risk, and delivering more tailored financial services \cite{ta2023specialized}. At the same time, the short, noisy, and sensitive nature of transaction descriptions, combined with limited data accessibility, has constrained academic progress. Prior work notes that bank transaction classification studies are relatively few, despite the importance and challenges of this task \cite{ta2023specialized}. Transaction classification faces significant difficulties including numerous categories and varying definitions, vocabularies, and spending patterns across companies, making it difficult for a single, shared model to achieve high classification accuracy uniformly across all companies. For example, transactions labeled as "Office Supplies" in one company might be classified as "General Expenses" in another company due to different business rules or accounting practices. However, models should also leverage common patterns across companies for better generalization, especially for companies with limited data where company-specific models cannot be effectively trained.

This suggests that combining both company-specific models and a shared model may be beneficial, as most transactions exhibit company-specific patterns that do not generalize across companies, while still leveraging common patterns for better coverage. For company-specific modeling, decision trees\cite{breiman1984cart} are particularly suitable due to their interpretability. Extracting rules from decision trees by treating each root-to-leaf path as a decision rule is a well-established and effective approach. Rules are transparent and conducive to human validation and operational workflows \cite{tetteh2025greedy}. Research in fraud detection has demonstrated that extracting high-precision rules from tree models through greedy selection can maintain or improve performance while simplifying decision logic \cite{martins2024riff}. Together, these findings suggest that using decision tree rules provides an attractive solution for financial applications, offering both interpretability and efficient performance.

This paper tackles multi-class classification of financial transactions with a two-stage model that combines company-specific decision-tree rules with a shared MLP-Mixer \cite{tolstikhin2021mlp} model. Concretely, for each company, we train a decision tree and treat each root-to-leaf path as a candidate rule. We retain only rules whose training accuracy exceeds a preset threshold. At inference time, if a transaction is covered by any company-specific rule, we accept that label, otherwise we fall back to the shared MLP-Mixer model. Our approach extends rule extraction from trees \cite{tetteh2025greedy}\cite{martins2024riff}, and combines company-specific rules with a shared model to handle cross-company differences and class imbalance while balancing accuracy and cost.

The benefits include:
\begin{itemize}
\item Fast, high-precision classification of company-specific patterns
\item Strong coverage of difficult cases through the shared model
\item High interpretability from rule-based explanations
\end{itemize}

We evaluate our approach on two datasets: a large private multi-company dataset from freee, a leading cloud-based accounting software platform in Japan, and the public MoneyData corpus. On the private dataset, which contains real transactions from companies categorized by transaction volume (heavy, middle, light groups of 5,000 companies each), the two-stage method consistently outperforms both single-model baselines across all groups: heavy (0.715 vs. 0.642 tree-only, 0.621 mixer-only), middle (0.700 vs. 0.636, 0.626), and light (0.712 vs. 0.677, 0.612). The rule layer alone achieves very high precision (0.864–0.890) with moderate coverage (44–52\%), while providing substantial computational savings. On the public MoneyData dataset, the shared MLP-Mixer attains the highest accuracy (0.971), but the two-stage model reaches comparable performance (0.968) while being 7.4× faster on average (0.324 s vs. 2.382 s), with rules alone achieving 0.990 accuracy at 0.868 coverage. These results demonstrate that while the field increasingly relies on large neural models, company-specific approaches using simpler models like decision trees retain practical value. Our work shows that combining company-specific models with a shared neural network can outperform either approach alone, offering benefits in interpretability, speed, and operational efficiency alongside accuracy.

The remainder of the paper is organized as follows. We first review related work on bank transaction classification, rule extraction from decision trees, and rule induction for fraud. We then detail our method (company-level rule extraction, thresholding and fallback inference) and evaluate it on real data, demonstrating accuracy and cost.

\section{Related Work}

\subsection{Transaction text classification}
Bank transaction descriptions are short and noisy with sensitive elements. As shown in the research \cite{ta2023specialized}, careful preprocessing is crucial for accuracy, and limited data access has constrained academic research. Language-aware cleaning and external resources help but require careful design. Simple features like TF-IDF\cite{salton1988term} with SVM\cite{cortes1995support}/logistic regression provide strong, robust performance with limited training data, while Word2Vec\cite{mikolov2013distributed} features with random forests\cite{breiman2001random} can achieve higher performance. 

\subsection{Decision trees, rule extraction, and distributed data}
Decision trees can be converted into rules by treating each root‑to‑leaf path as an if–then rule, making them easy to audit and operate. In settings where data is distributed across multiple sources, the data often cannot be centralized due to privacy or logistics constraints. While centralized ensembles (RF~\cite{breiman2001random}, XGBoost~\cite{chen2016xgboost}, LightGBM~\cite{ke2017lightgbm}, CatBoost~\cite{prokhorenkova2018catboost}) achieve high accuracy, they may not meet interpretability and scalability requirements.

Tetteh et al.~\cite{tetteh2025greedy} present a greedy method to extract general rules across multiple trees, with a parameter controlling the trade‑off between rule length and generalization while maintaining classification quality. This aligns with our approach of extracting high-precision paths as company-specific rules.

\subsection{Rule induction for fraud with low false positive rate constraints}
Fraud detection requires strict false-positive limits while maintaining high recall. RIFF\cite{martins2024riff} extracts candidate rules from tree leaves and selects them greedily by precision on a hold‑out set under a target false positive rate, creating rule sets suitable for low false positive operations. Experiments show that RIFF can match or exceed source tree recall at fixed false positive rate while greatly reducing the number of rules. This work demonstrates that selecting only high-precision rules can maintain accuracy while simplifying rule sets, supporting our approach of extracting high-accuracy rules for company-specific patterns.

\subsection{Positioning of our work}
Prior work shows that: (i) preprocessing and single multi-class classifiers work well for short, imbalanced transaction text \cite{ta2023specialized}, (ii) tree‑derived rules are interpretable and practical \cite{tetteh2025greedy}, and (iii) selective rule induction maintains accuracy under low false positive rate constraints \cite{martins2024riff}.

Our approach combines company-specific rules with a shared MLP-Mixer. Rules handle clear company-specific patterns quickly, while the shared model covers remaining cases. This targets better balance of interpretability, accuracy, and cost while handling cross-company differences and long-tail categories.

\section{Method}
\subsection{Objective}
We note that our primary focus is on demonstrating how company-specific models can effectively complement a shared global model. The MLP-Mixer serves as our shared neural component, but our main contribution lies in showing how decision tree rules can enhance overall system performance while providing the interpretability and efficiency benefits that pure global neural approaches cannot offer. We address multi-class classification of bank transactions with three goals: high accuracy, fast/low-cost inference, and practical interpretability. To this end, we combine lightweight, company-specific decision-tree rules with a single shared MLP-Mixer model in a two-stage design that leverages the complementary strengths of both components. The rule layer provides fast and interpretable decisions for clear company-specific patterns, while the shared MLP-Mixer handles cases that are uncovered, ambiguous, or represent long-tail scenarios across companies. Additionally, the shared MLP-Mixer can serve new companies that lack sufficient historical data for building company-specific rules. This three-way comparison allows us to isolate the individual contributions of company specificity through decision trees, cross-company representation learning through the Mixer, and their combined effect in the sequential two-stage model.

\subsection{Models}
We consider two model families and later compare three usage settings.

\subsubsection {Decision tree (per company)}
A decision tree is a model that recursively partitions the feature space using binary splits to classify instances \cite{breiman1984cart}. CART (Classification and Regression Trees) builds a binary tree by selecting splits that minimize an impurity measure at each node. For classification, it commonly uses Gini impurity or entropy. We use CART with Gini impurity following scikit-learn's default.

For training data $\mathcal{D}=\{(x_i,y_i)\}_{i=1}^n$ with $x_i\in\mathbb{R}^d, y_i\in\{1,\dots,K\}$, the Gini impurity at node $t$ is
\[ G(t)=1-\sum_{k=1}^K p_k(t)^2, \]
where $p_k(t)$ is the empirical class probability. CART greedily selects splits that maximize the impurity decrease and recurses until stopping conditions are met. For prediction, an input $x$ is routed to a leaf node $\ell$, and the predicted class is $\hat{y}(x) = \arg\max_k p_k(\ell)$.

We train a separate decision tree for each company using that company's features. Each root-to-leaf path in the tree represents a conjunction of conditions and is treated as a rule. 

For rule extraction, we extract all unique paths from the training data and evaluate their accuracy. A rule's accuracy is computed as the fraction of correctly classified training samples that follow the same path. In the two-stage model, we retain only rules with training accuracy above a threshold $\tau$ (e.g., $\tau = 0.85$). While a fixed threshold is used in our main experiments for simplicity and scalability, the optimal value can vary across companies, a factor we analyze in Section 4.4. During inference, test samples are classified using these high-accuracy rules if their feature values satisfy the rule conditions. Otherwise, they are passed to a shared MLP-Mixer model. This selective prediction achieves higher precision on the covered samples while maintaining coverage through the two-stage design. In the tree-only baseline, the tree is used as a standard predictor without rule filtering.

\subsubsection {MLP-Mixer (shared)} 
MLP-Mixer is a neural architecture that relies exclusively on multilayer perceptrons, eliminating both convolutions and self-attention mechanisms \cite{tolstikhin2021mlp}. The model employs two distinct types of MLPs: token-mixing MLPs for mixing information across tokens and channel-mixing MLPs for mixing information across feature channels.

The architecture receives input as a two-dimensional representation $\mathbf{X} \in \mathbb{R}^{S \times C}$, where $S$ is the number of tokens and $C$ is the feature dimension. Each layer consists of two MLP blocks: a token-mixing MLP that operates on columns of $\mathbf{X}$ (applied to transposed input $\mathbf{X}^T$) with mapping $\mathbb{R}^S \mapsto \mathbb{R}^S$ and shared across all columns, and a channel-mixing MLP that operates on rows of $\mathbf{X}$ with mapping $\mathbb{R}^C \mapsto \mathbb{R}^C$ and shared across all rows.

The Mixer layer operations are formulated as:
\begin{align}
\mathbf{U}_{*,i} &= \mathbf{X}_{*,i} + \mathbf{W}_2 \sigma\left(\mathbf{W}_1 \text{LayerNorm}(\mathbf{X})_{*,i}\right), \quad \text{for } i = 1 \ldots C, \\
\mathbf{Y}_{j,*} &= \mathbf{U}_{j,*} + \mathbf{W}_4 \sigma\left(\mathbf{W}_3 \text{LayerNorm}(\mathbf{U})_{j,*}\right), \quad \text{for } j = 1 \ldots S.
\end{align}

Here $\sigma$ is the GELU nonlinearity. The first equation represents token-mixing operations across the spatial dimension, while the second represents channel-mixing operations across the feature dimension. The architecture employs parameter sharing where the same token-mixing MLP processes all channels and the same channel-mixing MLP processes all tokens, providing computational efficiency with linear scaling in the number of tokens.

We train a single MLP-Mixer model using data from all companies combined.

\subsection{Inference pipeline and comparison settings}
We compare three settings to quantify the trade-offs among accuracy, speed/cost, and interpretability.

In the per-company decision tree setting, each company uses only its own trained tree for predictions without any rule-threshold filtering. The shared MLP-Mixer setting employs a single model that predicts for all companies. Our proposed two-stage model combines both methods as illustrated in Fig.1. The inference pipeline first applies a company-specific rule layer that checks whether the input matches any retained rule from the company's decision tree. Since tree rules correspond to mutually exclusive root-to-leaf paths, a matching rule directly outputs its associated label. If no rule matches in the first stage, the transaction is classified using the shared MLP-Mixer model in the second stage.

\begin{figure}[htbp]
  \centering
  \includegraphics[width=0.7\textwidth]{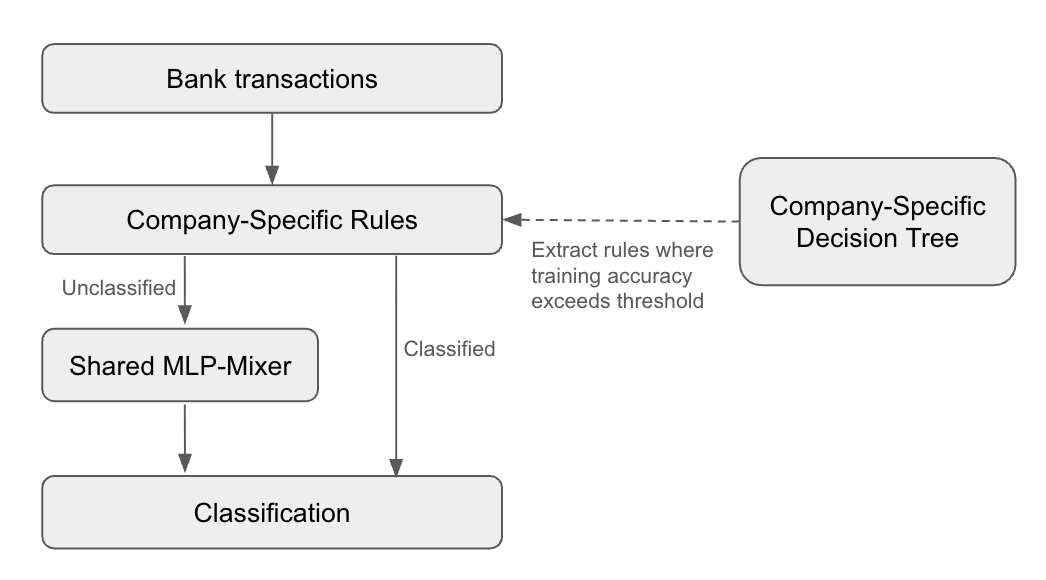}
  \caption{Two-stage inference pipeline}
  \label{fig:two-stage}
\end{figure}

\section{Experiment}
\subsection{Setup and evaluation metrics}
We compare our proposed two-stage model against two single-model baselines across three settings: 
\begin{itemize} 
    \item \textbf{Decision tree only}: Per-company decision trees trained independently 
    \item \textbf{MLP-Mixer only}: A single shared model across all companies 
    \item \textbf{Proposed two-stage model}: Company-specific rules first, with fallback to the shared MLP-Mixer when no rule applies 
\end{itemize}

\textbf{Decision tree configuration.} We use scikit-learn's DecisionTreeClassifier \cite{pedregosa2011scikit} with different hyperparameters for each dataset based on their characteristics: for MoneyData, we set \texttt{max\_depth=20} and \texttt{min\_samples\_leaf=2}; for the private dataset, we use \texttt{max\_depth=15} and \texttt{min\_samples\_leaf=10}.

\textbf{Rule extraction and filtering.} For the two-stage model, we convert each root-to-leaf path in a company's decision tree into a rule and retain only rules whose training accuracy exceeds a threshold. We set this threshold to 85\% for the private dataset as a fixed baseline, and tune it on a validation set for MoneyData, selecting 95\% to maximize overall accuracy. The decision tree baseline uses standard tree prediction without rule filtering.

\textbf{MLP-Mixer configuration.} We implement two different scales of MLP-Mixer models depending on the dataset characteristics and requirements. 

For MoneyData, we use a lightweight configuration with the following architecture: 2 mixer blocks, embedding dimension \texttt{dim=32}, dropout rate \texttt{dropout=0.1}, and expansion factor of 4 for the internal MLP layers. The input embedding layer maps single-dimensional features to 32-dimensional representations. The token-mixing layers use 1D convolutions with input dimension 421 tokens expanded to 1684 hidden units, while channel-mixing layers use linear transformations from 32 to 128 hidden dimensions. The model contains approximately 2.86M total parameters. We train for 100 epochs with batch size 32, using Adam optimizer (learning rate 0.001, weight decay $10^{-4}$) and exponential learning rate decay. Input features are normalized using StandardScaler, and we apply gradient clipping with maximum norm 1.0 for training stability.

For the private dataset, we employ a significantly larger architecture containing approximately 25.5M parameters (9× larger than the MoneyData model) to handle the complexity and scale of real multi-company transaction data.

\textbf{Runtime evaluation.} For MoneyData, we measure inference time averaged over three runs to account for runtime variability.

\subsection{Datasets}
We evaluate on two datasets with different characteristics. The private internal dataset contains real transactions from freee, a leading cloud-based accounting software platform in Japan. freee processes numerous transactions every day, requiring automated transaction classification at scale. This dataset includes free-text descriptions and structured attributes. The dataset more closely reflects real multi-company deployments, exhibiting stronger cross-company distribution shifts in vocabularies, transaction amounts, and behavioral patterns. These characteristics increase the value of per-company decision trees and make our two-stage design more representative of production settings.

The second dataset is MoneyData, an open retail bank transaction dataset with approximately 6,500 transactions released by the MoneyVis paper \cite{firat2023money}. MoneyData includes columns such as Transaction Number, Transaction Date, Transaction Type, Transaction Description, Debit Amount, Credit Amount, Balance, Category, Location City, and Location Country. We treat each Location City as one "company," training company-specific models per city and the shared model on the union of all cities. However, this City-as-company setup serves only as a proxy for real multi-company scenarios and may differ from actual company-level transaction streams in vocabulary heterogeneity, behavioral patterns, and available structured attributes.

MoneyData also exhibits highly uneven data volume across cities. In our splits, only four cities contain at least 20 transactions, with the top two cities accounting for most of the data. This skew influences both threshold tuning and end-to-end accuracy, potentially dampening the apparent benefit of per-company rules relative to a single shared model. Nevertheless, transaction-volume imbalance across entities is common in real-world deployments, making this aspect of MoneyData realistic despite the limitations of the City-as-company mapping.

\subsection{Features and preprocessing}
We standardize text and derive both textual and structured features for model training. The exact preprocessing pipeline differs slightly between datasets to accommodate their distinct characteristics.

For the private dataset, we apply comprehensive Japanese text normalization to transaction descriptions. We first clean the text through: removal of all digits using regular expressions, elimination of special characters including diacritical marks, interpuncts, and ideographic spaces, and filtering to retain only Japanese characters (Hiragana, Katakana, and Kanji). After cleaning, we perform morphological analysis using MeCab via the fugashi library with chunked processing to handle large text volumes efficiently. We remove common Japanese stopwords including particles, auxiliary verbs, and functional words. The tokenized text is then used to construct company-specific keyword features through three approaches: curated list of 200 terms that appear at least 10 times within each company, the company's top 20 most frequent terms, and 20 company-distinctive terms identified through TF-IDF scoring. Only keywords appearing more than 10 times within a company's transactions are retained to ensure statistical reliability. Each keyword becomes a binary feature indicating its presence in the transaction description. The structured features include transaction amount, credit/debit classification flag, description length, and additional categorical attributes that are encoded to numeric values to facilitate model training.

For MoneyData, we apply English text normalization to transaction descriptions. The normalization process includes: Unicode NFKC normalization to standardize character representations, consecutive whitespace compression to single spaces, removal of control characters, consolidation of various horizontal bar characters (hyphens, dashes, minus signs) to a single hyphen-minus, removal of noise symbols including punctuation and special characters, replacement of numeric sequences with a "NUM" token, and lowercase conversion of all alphabetic characters. We then construct per-company vocabulary dictionaries by tokenizing the normalized text through whitespace splitting. Each company's dictionary retains words that appear at least three times within that company's transactions while excluding overly common words that appear in at least 95\% of the company's documents, with a maximum vocabulary size of 5,000 words per company. These company-specific vocabularies are used to create multi-hot vectors, where each feature indicates the presence of a particular word in the transaction description. The structured features include dummy-encoded Transaction Type, the amount value extracted from either Debit Amount or Credit Amount columns, a binary flag indicating whether the amount represents a debit or credit transaction, and the length of the transaction description.

\subsection{Results on the private dataset}
Based on transaction volume, we categorized companies into three groups: heavy, medium, and light, and sampled 5,000 from each. Table 1 summarizes the number of test transactions: mean transactions per company are 1,466 (heavy), 597 (middle), and 193 (light). Accuracy results by model are shown in Table 2.

\begin{table}[htbp]
\centering
\caption{Number of transactions in test datasets by company group}
\label{tab:dataset_info}
\setlength{\tabcolsep}{6pt}
\makebox[\textwidth][c]{%
\begin{tabular}{lS[table-format=7.0]S[table-format=4.0]}
\toprule
Dataset (Companies) & {Total Transactions} & {Mean Transactions per Company} \\
\midrule
Heavy (5000) & 7331771 & 1466 \\
Middle (5000) & 2985399 & 597 \\
Light (5000) & 963338 & 193 \\
\bottomrule
\end{tabular}
}
\end{table}

\begin{table}[htbp]
\centering
\caption{Results on the private dataset across different models}
\label{tab:accuracy_results}
\setlength{\tabcolsep}{6pt}
\renewcommand{\arraystretch}{1}
\makebox[\textwidth][c]{%
\begin{tabular}{lccccc}
\toprule
Dataset & \makecell{Decision Tree\\Accuracy} & \makecell{MLP-Mixer\\Accuracy} & \makecell{Two-Stage\\Accuracy} & \makecell{Stage1\\Accuracy} & \makecell{Stage 1\\Coverage} \\
\midrule
Heavy & 0.642 & 0.621 & \textbf{0.715} & 0.864 & 0.519 \\
Middle & 0.636 & 0.626 & \textbf{0.700} & 0.866 & 0.441 \\
Light & 0.677 & 0.612 & \textbf{0.712} & 0.890 & 0.473 \\
\bottomrule
\end{tabular}
}
\end{table}

Two-stage model achieves the best performance across all company groups. The two-stage model reaches accuracy of 0.715 for heavy companies, 0.700 for middle companies, and 0.712 for light companies, consistently outperforming both single models in every group. The two-stage model works well due to complementary strengths: locally optimized simple models and a globally trained complex model. Company-specific decision trees effectively capture company-level patterns like vocabularies, amount ranges, and transaction types, while the shared MLP-Mixer handles ambiguous cases and rare categories that individual company models struggle with. This division allows clear company-specific cases to be processed by fast rules while complex cases benefit from the shared model's broader knowledge. 

Among single models, decision trees outperform MLP-Mixer across all groups. This suggests that for our private dataset, capturing company-specific patterns is more important than leveraging cross-company generalization. The company-specific decision trees better handle the distinct transaction patterns across different companies compared to the shared model approach. The two-stage model provides substantial improvements over the stronger single model, with gains of +0.073 (+11.4\%) for heavy companies, +0.064 (+10.1\%) for middle companies, and +0.035 (+5.2\%) for light companies. The largest improvements occur in heavy and middle groups. We hypothesize that these groups benefit most from the two-stage approach because they have sufficient data to train effective company-specific rules while still containing enough complex cases that require the shared model's broader knowledge. Light companies, while showing substantial improvement, may have fewer complex transactions that necessitate the shared model, while their smaller datasets still allow decision trees to capture the main patterns effectively.

Stage 1 alone demonstrates a precision-coverage trade-off. Rules created by Stage 1 achieve high accuracy but limited coverage with 85\% accuracy threshold filter: 0.864 accuracy with 51.9\% coverage for heavy companies, 0.866 accuracy with 44.1\% coverage for middle companies, and 0.890 accuracy with 47.3\% coverage for light companies. The limited coverage (around 50\%) indicates that the remaining transactions are difficult to classify with high-precision rules, highlighting the necessity of Stage 2 to handle these challenging cases. Interestingly, middle companies show the lowest coverage (44.1\%) despite having moderate data volumes. We hypothesize that heavy companies, with the most data, can discover high-precision rules that match many cases, resulting in the highest coverage (51.9\%). Light companies, while having limited data, may be dominated by a small number of distinctive patterns that are easier to capture with compact rules, leading to higher coverage (47.3\%) than middle companies. Middle companies may represent an intermediate complexity where transaction patterns are too diverse for simple rules but insufficient data exists to capture this diversity effectively.

Performance remains stable even for companies with limited data. Light companies (averaging 193 transactions each) achieve comparable accuracy (0.712) to other groups despite data constraints. This stability comes from combining the strengths of both models: decision trees work well with small datasets, as shown by their better performance than MLP-Mixer for light companies (0.677 vs 0.612). The MLP-Mixer, trained on data from all companies, provides generalizable knowledge that handles samples the decision tree rules miss.

Regarding inference time performance, we measured the computational efficiency of each approach on the private dataset. The decision tree-only model demonstrates exceptional speed across all company groups, requiring 196 seconds for the heavy group (5,000 companies), 68 seconds for the middle group, and 46 seconds for the light group. In contrast, the MLP-Mixer model results in substantially longer inference times. Based on measurements showing an average of 0.1 seconds per transaction prediction, the estimated total inference time for MLP-Mixer alone would be 204 hours for the heavy group, 83 hours for the middle group, and 27 hours for the light group. The two-stage model combines the efficiency of decision tree rules with the fallback MLP-Mixer, resulting in estimated inference times of 106 hours for the heavy group, 37 hours for the middle group, and 13 hours for the light group. These MLP-Mixer timing estimates are approximate due to computational constraints. The two-stage approach reduces inference time by approximately half because the decision tree handles around 50\% of transactions with negligible processing time, requiring MLP-Mixer inference only for the remaining cases. The results demonstrate that the two-stage model provides substantial computational savings compared to using MLP-Mixer alone, while maintaining superior accuracy performance.

\subsubsection{Company-specific threshold tuning analysis}
To investigate whether the fixed accuracy threshold of 85\% is optimal across all companies, we conducted an additional experiment on threshold tuning. We randomly sampled 500 companies from middle companies and performed company-specific threshold optimization for each. For threshold tuning, we employed Optuna\cite{akiba2019optuna}, a hyperparameter optimization framework, to maximize the end-to-end accuracy of the two-stage model. The threshold search space ranged from 50\% to 100\%, and we ran 50 trials per company to identify the optimal threshold value. 

The tuned thresholds showed considerable variation across companies, with a mean of 78.9\% (10th percentile: 51.0\%, 90th percentile: 99.0\%), suggesting that the optimal threshold differs substantially across companies.

Table 3 summarizes the performance comparison between fixed and tuned thresholds. The results demonstrate that threshold tuning yields improved performance. While the fixed threshold (85\%) achieved an overall accuracy of 0.701 with Stage 1 accuracy of 0.860 (coverage: 0.440), the tuned thresholds improved overall accuracy to 0.735 with Stage 1 accuracy of 0.835 (coverage: 0.509). Notably, the tuned approach increased Stage 1 coverage by approximately 7 percentage points (from 44.0\% to 50.9\%), allowing more transactions to be classified by interpretable decision tree rules, although with a slight decrease in Stage 1 accuracy. This trade-off between coverage and accuracy at Stage 1 ultimately resulted in a 3.4 percentage point improvement in overall system accuracy.

\begin{table}[htbp]
\centering
\caption{Company-specific threshold tuning results}
\label{tab:tuning_results}
\setlength{\tabcolsep}{6pt}
\renewcommand{\arraystretch}{1}
\makebox[\textwidth][c]{%
\begin{tabular}{lcc}
\toprule
 & Fixed Threshold (85\%) &  Tuned Threshold\\
\midrule
Two-Stage Accuracy & 0.701 & \textbf{0.735}\\
Stage 1 Accuracy & \textbf{0.860} & 0.835\\
Stage 1 Coverage & 0.440 & \textbf{0.509}\\
\bottomrule
\end{tabular}
}
\end{table}

These findings indicate that while our fixed threshold approach provides a reasonable baseline, company-specific tuning can further enhance performance. However, the improvement comes at the cost of additional computational overhead for threshold optimization per company (50 trials × 500 companies = 25,000 additional training iterations in this experiment). The mean tuned threshold of 78.9\% being lower than our fixed value of 85\% suggests that, on average, our approach may have been slightly conservative, prioritizing precision over coverage in Stage 1 classification. The threshold value controls the trade-off between Stage 1 coverage and accuracy, with the optimal value varying across companies.

\subsection{Results on the public dataset (MoneyData)}
For MoneyData, we treat each Location City as one company and train per-city trees and a single shared MLP-Mixer. The rule threshold is tuned on a validation set to maximize overall accuracy; the selected value is 95\%, which is stricter than the 85\% used for the private dataset. This setting prioritizes rule precision while keeping coverage high enough to improve end-to-end performance. Table 4 reports accuracy and total inference time on the test set. Inference time is the average of three runs.

Note that the MLP-Mixer model used for MoneyData has a much smaller architecture (2.86M parameters) compared to the private dataset model (25.5M parameters), resulting in significantly faster inference times. This architectural difference explains the substantial gap in computational requirements between the two datasets.

\begin{table}[htbp]
\centering
\caption{Performance comparison on MoneyData}
\label{tab:label_name}
\setlength{\tabcolsep}{6pt}
\renewcommand{\arraystretch}{1}
\makebox[\textwidth][c]{%
\begin{tabular}{lcccc}
\toprule
 & Decision Tree & MLP-Mixer & \makecell{Two-Stage} & \makecell{Stage 1\\(Coverage)}\\
\midrule
Accuracy & 0.955 & 0.971 & 0.968 & 0.990 (0.868) \\
Inference Time (s) & 0.007 & 2.382 & 0.324 & - \\
\bottomrule
\end{tabular}
}
\end{table}

MLP-Mixer alone achieves the highest accuracy, with the two-stage model performing very closely. Under the City as company assumption, distributional differences between cities appear smaller than in private datasets, and the overall data size as well as the number of cities remain limited. This reduces the benefit of per-company trees, allowing the single high-capacity shared model, which benefits from training on the larger combined dataset, to slightly outperform the others.

The two-stage model demonstrates significantly faster processing at nearly identical accuracy. It runs in 0.324 seconds on average, about 7.4× faster than MLP-Mixer alone (2.382 seconds), while achieving 0.968 vs 0.971 accuracy. The 95\% threshold proves optimal for MoneyData, enabling high coverage (86.8\%) at exceptional precision (0.990 accuracy), which explains most of the speedup. This shows that within-city patterns are consistent and can be captured by short, high-precision rules, allowing the two-stage model to deliver high accuracy with lower latency and costs.

\section{Conclusion}
This work addressed multi-class classification of bank transactions under realistic multi-company settings by combining two complementary components: (i) company-specific decision-tree rules for fast, interpretable decisions on clear patterns, and (ii) a shared MLP-Mixer model for remaining cases. The design balances accuracy, speed, and interpretability.

Results across two datasets support this approach. On a large private dataset, the two-stage model consistently outperformed single-model baselines across all company groups. Per-company decision trees captured company-specific patterns well enough to beat the shared MLP-Mixer alone, while the fallback Mixer handled difficult cases, achieving the best overall performance. The rule layer alone delivered very high precision at moderate coverage (44–52\%), providing controllable precision–coverage trade-offs for high-stakes applications. On MoneyData, where cross-company differences are smaller under the City as company proxy, the shared model achieved top accuracy, but the two-stage model matched it while being 7× faster since 87\% of transactions were handled by rules.

Operationally, this suggests a practical deployment strategy: lightweight per-company trees handle most easy cases with interpretable rules, while one shared model maintains robustness without requiring many heavy models. The proportion of rule-handled traffic directly reduces latency and compute costs, and rule transparency aids auditing.

Future work includes: (1)Exploring richer text preprocessing to further improve accuracy; (2)Large Language Model (LLM) assisted rule generation and comparison with tree-derived rules; (3)Developing low-cost, automated methods for company-specific rule threshold optimization; (4)Comparing the shared neural component (MLP-Mixer) with other neural architectures, such as Transformers or BERT, to evaluate their effectiveness.

Overall, the results show that combining company-level decision tree rules with a shared MLP-Mixer model provides a strong and practical approach for transaction classification in multi-company financial settings.

\bibliographystyle{unsrt}
\bibliography{references}

\end{document}